\documentclass[conference]{IEEEtran}

\usepackage{times}
\usepackage{booktabs}
\usepackage{multirow}
\usepackage{graphicx}
\usepackage{capt-of}
\usepackage{amsmath,amssymb}
\usepackage[table]{xcolor}
\usepackage[numbers]{natbib}
\usepackage{multicol}
\usepackage{placeins}
\usepackage[bookmarks=true,hidelinks]{hyperref}

\definecolor{oursgreen}{RGB}{232,245,233}
\definecolor{oursheader}{RGB}{200,230,201}

\begin{document}
\bstctlcite{authorlimits}
\title{%
    CHIMERA: Compact Hybrid Intelligence for Precise
    Long-Horizon Robotic Assembly%
}

\author{
    \authorblockN{
        Kei Suzuki\textsuperscript{1,2,$\dagger$},
        Alexander Schperberg\textsuperscript{1,$\dagger$},
        Jing Liu\textsuperscript{1},
        Toshiaki Koike-Akino\textsuperscript{1}
    }
    \authorblockA{
        \textsuperscript{1}Mitsubishi Electric Research Laboratories (MERL),
        Cambridge, MA, USA\\
        \textsuperscript{2}Mitsubishi Electric Corporation (MELCO),
        Japan\\[3pt]
        {\small\textit{$\dagger$ Equal contributors}}
    }
}


\maketitle

\begingroup
\renewcommand{\thefootnote}{*}
\endgroup

\begin{abstract}
Recent advances in Vision-Language-Action (VLA) models have demonstrated promising capabilities in robotic manipulation. However, accomplishing long-horizon tasks involving precision-critical and contact-rich manipulation remains challenging, particularly under limited computational resources. We present CHIMERA (Compact Hybrid Intelligence for Multi-skill Efficient Robotic Autonomy), a framework for long-horizon robotic assembly. CHIMERA integrates three complementary components: (i) a hybrid architecture that orchestrates both learned policies and model-based control through high-level reasoning, (ii) human-in-the-loop residual learning that improves manipulation precision and recovery capabilities, and (iii) model compression that facilitates the deployment of multiple models on a single GPU. We evaluate the proposed method on a challenging humanoid furniture assembly task involving grasping, alignment, insertion, thread engagement, fastening, and table flipping. CHIMERA completed the full assembly task in 80\% of trials, compared with 0\% for the $\pi_{0.5}$ baseline. Our compression method reduces GPU memory use for Qwen and $\pi_{0.5}$, with no observed degradation in task success rates.
\end{abstract}

\IEEEpeerreviewmaketitle

\section{Introduction}
\label{sec:introduction}
At the IROS 2026 IKEA furniture challenge \cite{humanoidIKEA2026}, no team completed the sequence from inserting a table leg to flipping the table upright using a humanoid robot. Even fastening one leg requires several distinct skills. The robot must insert the table leg completely upright with high precision, and maintain a perfect alignment as it presses and turns the leg, then repeatedly regrasp it to finish tightening. To accomplish several tasks in one long-horizon bimanual assembly and optimizing for both high success rate and speed is challenging and motivates our hybrid learning and model-based approach, \textit{CHIMERA}: Compact Hybrid Intelligence for Multi-skill Efficient Robotic Autonomy. Model-based control exploits the geometry of grasping and alignment, while learned policies handle more complex tasks such as insertion. A vision-language model verifies task completion before the robot advances to the next task. Through employing a hybrid approach, adding human-in-the-loop residual learning and verifying which and what models are best for a particular task, we can achieve high-success rate for long-horizon bimanual assembly.

However, this approach comes at a cost. Although the robot executes one skill at a time, several large models are used and share GPU memory, along with perception modules. Therefore, we place strong emphasis on our model compression techniques, which allow multiple models to fit the full system on a single GPU while preserving task performance. 

The main contributions are summarized as follows:
\begin{itemize}
    \item \textbf{Hybrid Intelligence Framework:}
    A hybrid framework integrating high-level
    reasoning, learned policies,
    and model-based control for long-horizon
    robotic assembly.

    \item \textbf{Human-in-the-Loop Residual Learning:}
    Residual learning from human intervention to improve
    precision and recovery capabilities in
    contact-rich manipulation.

    \item \textbf{Compact Model Deployment:}
    A model compression technique, \textit{AutoEinSort},
    enabling the entire framework to run on a single GPU
    while preserving task performance.

    \item \textbf{Hardware Validation:}
    Real-world validation on a challenging humanoid
    assembly task inspired by the IROS 2026 IKEA challenge~\cite{humanoidIKEA2026}.

\end{itemize}

\begin{figure}[!t]
    \centering
    \includegraphics[width=\columnwidth]{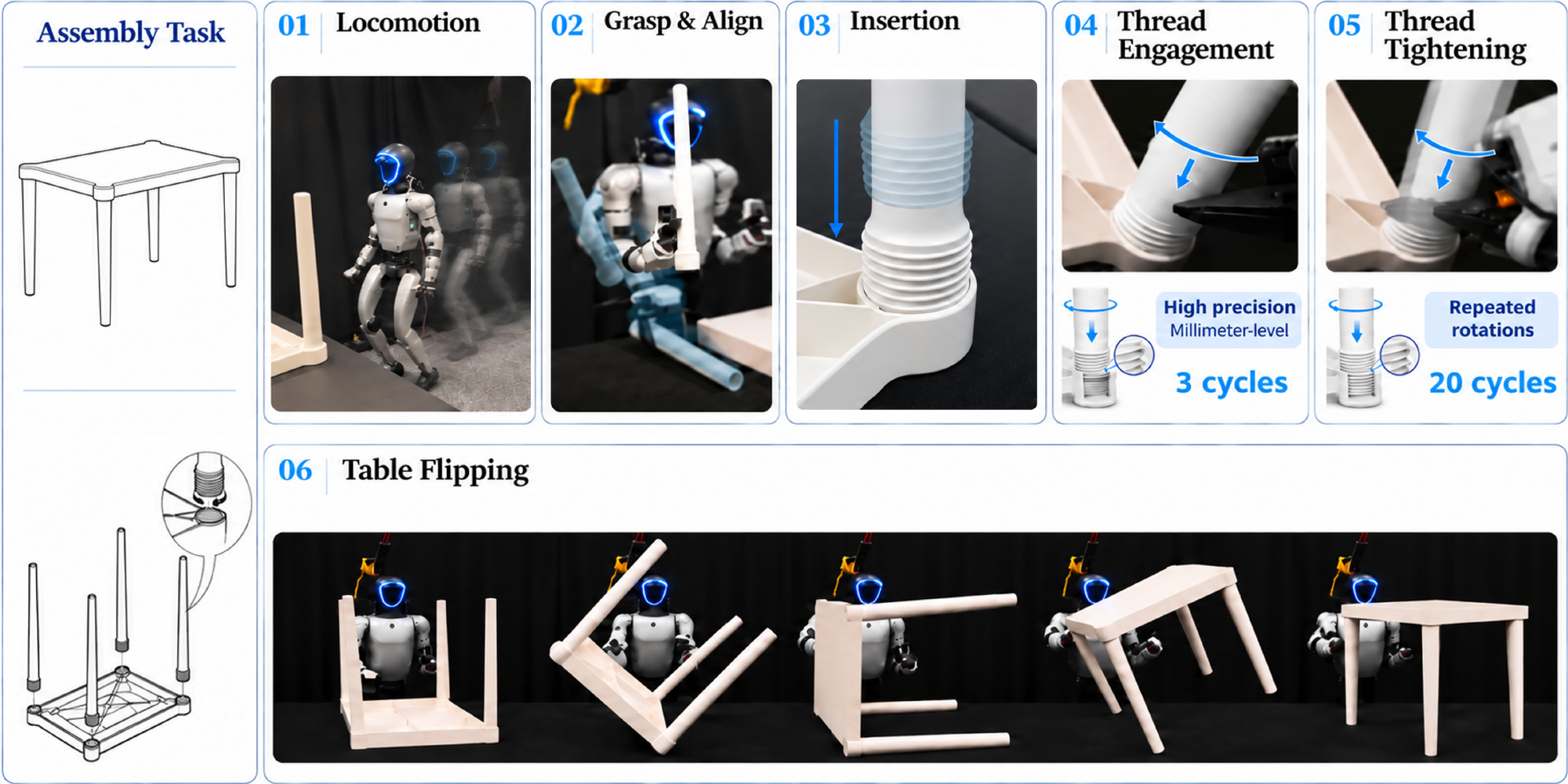}
    \caption{
        Long-horizon humanoid
        IKEA table assembly task, consisting of locomotion, 
        grasp and alignment, insertion,
        thread engagement, thread tightening,
        and table flipping.
        Thread engagement requires millimeter-level
        precision, whereas thread tightening
        involves repeated rotations and regrasping.
    }
    \label{fig:overview}
\end{figure}

\subsection{Paper Organization}
This paper is organized as follows. In Sec. \ref{sec:related_work}, we categorize the related works into three subsections: long-horizon furniture assembly in Sec.~\ref{sec:related_work:assembly}, learning from human corrections in Sec.~\ref{sec:related_work:human_learning}, and compact deployment of large models in Sec.~\ref{sec:related_work:compact_model}. 
In Sec.~\ref{sec:methods} we provide an overview of our methods, describing the high-level planner and heterogeneous skill pool in Sec.~\ref{sec:overview}, detailing the human-in-the-loop residual learning in Sec.~\ref{sec:residual_learning}, outlining our compact model method in Sec.~\ref{sec:compact_deployment}, and our experimental results in Sec.~\ref{sec:experimental_setup}.

\begin{figure*}[!t]
    \centering
    \includegraphics[width=0.94\textwidth]
    {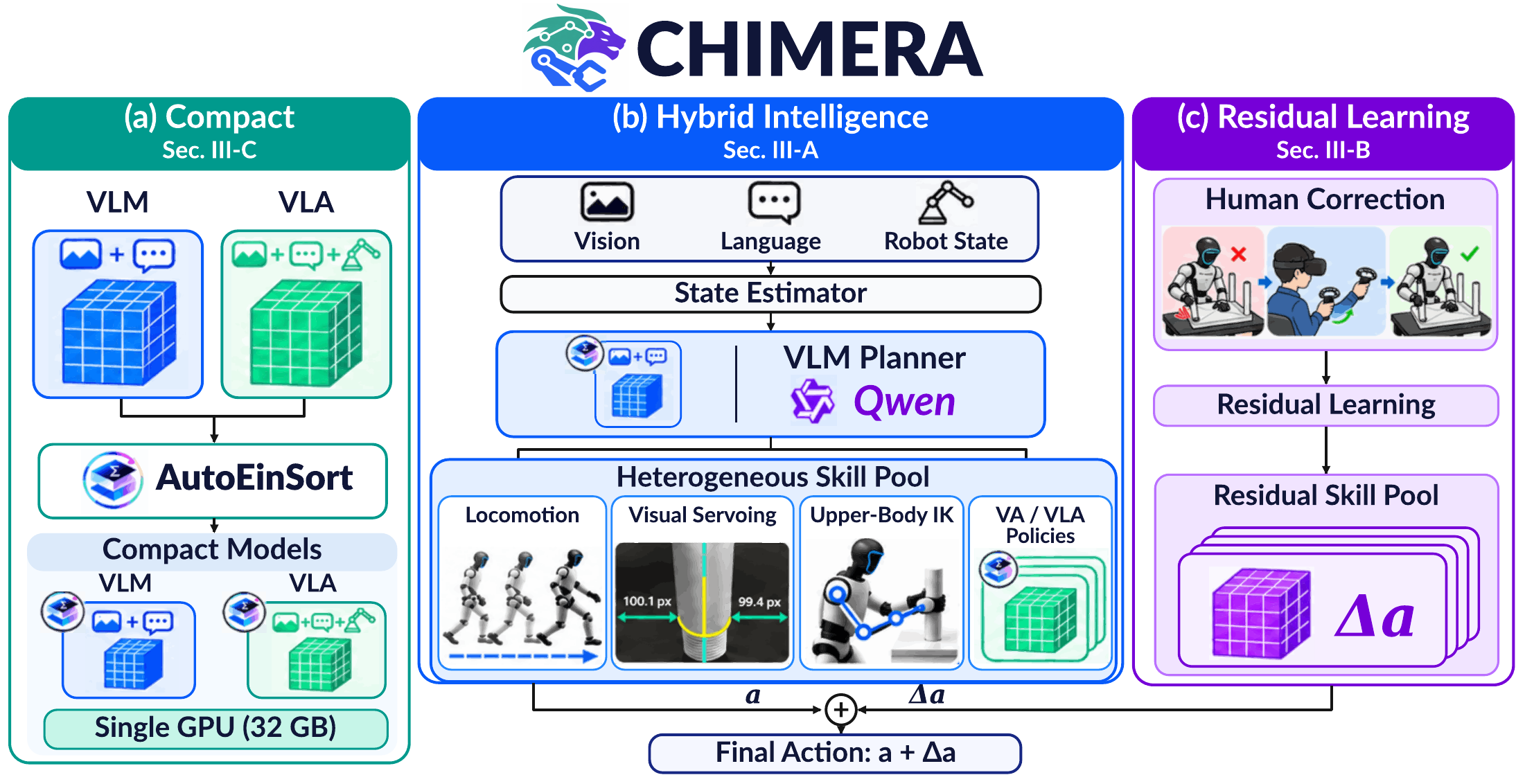}
    \caption{
    Precise long-horizon robotic assembly.
    (a) AutoEinSort compresses VLM and VLA models for
    deployment on a single GPU
    (Sec.~\ref{sec:compact_deployment}, Fig.~\ref{fig:autoeinsort}).
    (b) A VLM-based planner orchestrates heterogeneous action
    skills through high-level reasoning.
    (c) Human-in-the-loop residual learning improves manipulation
    precision and recovery through dynamic composition of
    specialized residual policies.
}
\label{fig:architecture}
\end{figure*}

\section{Related Work}
\label{sec:related_work}

\subsection{Long-Horizon Furniture Assembly}
\label{sec:related_work:assembly}
Only a few works demonstrate robotic assembly due to the complexity of its long-horizon and contact-rich nature. Some examples include force-guided dowel insertion to assemble a chair frame as shown in \cite{ruiz2018}, and FurnitureBench \cite{heo2023furniturebenchreproduciblerealworldbenchmark}, which includes screwing tasks on furniture adapted for a single arm. FurnitureVLA \cite{ma2026furniturevlalearninglonghorizonbimanual} achieves long-horizon chair assembly by jointly integrating joint actions with a continuous progress signal. However, they required a modified full-size furniture with magnetic connections, bypassing thread engagement and tightening. TEST \cite{lin2024generalizetouchingtactileensemble} uses tactile feedback to screw a single table leg in place. In CHIMERA, we do not make any modification of the furniture nor assume fixed camera position, and demonstrate all aspects of furniture assembly, such as grasping, insertion, thread engagement, furniture flipping, without additional sensor requirements such as force sensors. The work closest to ours is ARCH \cite{sun2025}, which uses specialized controllers for different skills. In contrast, our work employs a VLM to decide subtask completion and trains a residual learning policy, via human intervention data, to improve and adopt recovery action abilities.   

\subsection{Learning from Human Corrections}
\label{sec:related_work:human_learning}
Incorporating human corrections has also been studied in HIL-SERL \cite{luo2024hilserl} and RECAP \cite{recap2026} to improve manipulation policies. ResiP \cite{ankile2024imitationrefinementresidual} learns residual actions that correct a frozen assembly policy, while Compliant Residual DAgger \cite{ResidualDagger2025} and Res-HIL \cite{iavorskaia2026reshilhumanguidedresidualreinforcement} show how operators can supervise such corrections during contact-rich tasks. In contrast, CHIMERA learns separate residual
policies for different physical objectives,
rather than learning all corrections within
a single policy, and dynamically combines them. In addition, to avoid precise human demonstrations, we
use an LLM to automatically generate corrective
actions from human language instructions and
recorded robot executions.

\subsection{Compact Model Deployment}
\label{sec:related_work:compact_model}
The cost of VLA inference can be reduced by designing a smaller policy, as in SmolVLA \cite{shukor2025smolvlavisionlanguageactionmodelaffordable}, or by pruning language layers and visual tokens, as in EfficientVLA \cite{neurips2025}. OpenVLA \cite{kim2024openvlaopensourcevisionlanguageactionmodel} and QuantVLA \cite{zhang2026quantvlascalecalibratedposttrainingquantization} reduce memory use through post-training quantization, while BitVLA \cite{wang2026bitvla1bitvisionlanguageactionmodels} trains a policy with ternary weights. In this work, we develop our own technique, \textit{AutoEinSort}, to compress model weights by reordering tensor indices and factorizing the resulting low-rank structure, enabling the subtask-selection VLM and multiple VLA policies to run on a single GPU simultaneously.

\section{Proposed Methods}
\label{sec:methods}
\subsection{Overview of CHIMERA}
\label{sec:overview}
As illustrated in Fig.~\ref{fig:architecture}, CHIMERA combines model-based and learned manipulation skills for long-horizon furniture assembly. We select each subtask's skill based on success rate and execution time in preliminary experiments. For picking and coarse alignment, we estimate the part's centerline from stereo depth and a
SAM3 segmentation mask~\cite{carion2026sam3segmentconcepts}, then use
inverse kinematics and RRTConnect~\cite{rrtConnect} to plan the grasp and bring the part into alignment with its mating feature. For contact-rich tasks, we use either a diffusion policy~\cite{chi2023diffusionpolicy} or a $\pi_{0.5}$ vision-language-action policy~\cite{intelligence2025pi05visionlanguageactionmodelopenworld}, trained on data from~\cite{bitrobot2026humanoid}. To improve our policies and gain recovery ability, we develop the methodology outlined in Sec.~\ref{sec:residual_learning}, which includes human-in-the-loop residual learning.

At runtime, CHIMERA uses Qwen3-VL-8B-Instruct, a vision-language model (VLM), to determine when to advance to the next subtask. The VLM evaluates the current image and robot state against a task-specific completion prompt and reference images of the expected outcome. It enables a reliable multi-task orchestration compared to a na\"{i}ve elapsed time transition as tasks can vary across trials. 
We develop AutoEinSort, which reduces the computational cost of deploying multiple models, making our hybrid approach computationally feasible.

\subsection{Human-in-the-Loop Residual Learning}
\label{sec:residual_learning}
To improve manipulation precision and recovery
capabilities, we train
residual policies to adjust the actions of base policy.
When an operator can demonstrate corrective actions,
existing human-in-the-loop learning approaches,
such as Flow-DAgger~\cite{ResidualDagger2025} and
HIL-SERL~\cite{luo2024hilserl}, can be employed.
However, in our preliminary experiments on thread
engagement, these approaches failed to improve
the success rate, which remained at 0\%.
We hypothesize that these limitations arise from
the difficulty of learning multiple interacting
physical objectives within a single residual policy
and the practical infeasibility of demonstrating
corrective actions with millimeter-level precision
through human teleoperation. Furthermore, complex contact dynamics are difficult
to simulate accurately, limiting the applicability
of simulation-based residual reinforcement learning.
To address these challenges, we introduce dynamic
residual composition and automatic supervision.

\textbf{Dynamic Residual Composition.}
We decompose complex corrective behaviors into
multiple simpler residual policies.
For example, in thread engagement, separate residual
policies can be learned for rotating the part,
correcting lateral misalignment, and pushing the
part downward.
However, these policies may interfere with each
other when applied simultaneously.
To mitigate this interference, we assign each
residual policy to one of six motion axes
(three translational and three rotational)
for each robot arm. Additionally, we penalize
unintended motion along other axes during training
 data generation (see Eq.~\ref{eq:cross_axis_loss}).

The corrected action is expressed as
\begin{equation}
    \mathbf a_t =
    \mathbf b_t +
    \sum_{k=1}^{K}g_{k,t}\Delta\mathbf a_{k,t},
    \label{eq:residual_composition}
\end{equation}
where $\mathbf b_t$ is the nominal action,
$\Delta\mathbf a_{k,t}=f_{\theta_k}(\mathbf x_{k,t})$
is the correction generated by the $k$-th residual
policy with learnable parameters $\theta_k$,
$K$ denotes the number of residual policies,
and $g_{k,t}\in[0,1]$ is its activation weight.
Each residual policy is implemented as a multilayer
perceptron.
Depending on the physical objective, the input
$\mathbf x_{k,t}$ may include robot states,
nominal actions, and other observations.
The activation weights $g_{k,t}$ are determined
by the high-level planner, allowing residual
policies to be selectively activated, deactivated,
or simultaneously applied.

\textbf{Automatic Supervision.}
\label{sec:automatic_supervision}
Since demonstrating millimeter-level corrective
actions through teleoperation is often infeasible,
the operator instead provides language descriptions
of failure causes and desired corrections, e.g.,
``move the hand laterally by 3 mm'' or
``raise the gripper by 5 mm during regrasping.''
We then use GPT-6.1 Astra to automatically generate
corrective targets as
\begin{equation}
    \{\Delta\mathbf a_{k,t}^{\star}\}_{t}
    =
    \mathcal G_{\mathrm{LLM}}
    (L_k,\mathcal D_k,\mathcal F,J_k^{\mathrm{cross}}),
    \label{eq:automatic_target}
\end{equation}
where $L_k$ denotes the language instructions,
$\mathcal D_k$ denotes the recorded execution data,
including robot states, nominal actions, and visual
observations, and $\mathcal F$ represents the robot's
forward kinematics.
$J_k^{\mathrm{cross}}$ represents the cross-axis
cost used to mitigate interference between residual
policies, defined at each time step as
\begin{equation}
    J_{k,t}^{\mathrm{cross}}(\Delta\mathbf a) =
    \left\|
        (\mathbf I_6 -
        \mathbf e_{j(k)}\mathbf e_{j(k)}^\top)
        \mathbf J_t \Delta\mathbf a
    \right\|_2^2,
    \label{eq:cross_axis_loss}
\end{equation}
where $\mathbf J_t$ is the robot Jacobian evaluated
at the nominal joint configuration, and
$\mathbf e_{j(k)}$ is the unit vector along the
task-space axis $j(k)\in\{1,\ldots,6\}$ assigned
to the $k$-th residual policy.

Each residual policy is independently trained
using the generated corrective targets:
\begin{equation}
    \theta_k^\star =
    \arg\min_{\theta_k}
    \mathbb E_{t\sim\mathcal D_k}
    \left[
        \ell_{k,t}
        (f_{\theta_k}(\mathbf x_{k,t}),
        \Delta\mathbf a_{k,t}^{\star})
    \right],
    \label{eq:automatic_supervision}
\end{equation}
where $\ell_{k,t}$ measures the prediction error.
This approach enables the learning of precise
corrections from human language instructions,
even when successful executions are scarce and
the training data consists predominantly of
failed executions. For example, in thread
engagement, we trained residual policies using
only one successful and nine failed executions.

\subsection{Compact Model Deployment}
\label{sec:compact_deployment}

\textbf{EinSort.}
Let $X\in\mathbb R^{d_1\times\cdots\times d_K}$ be a weight tensor with
index set $\mathcal I$. EinSort~\cite{koikeakino2026einsortsortingneedtensorizing} chooses a
data-dependent bijection $\pi:\mathcal I\to\mathcal I$ to reorder the entry. 
A low-rank tensor
network $\mathcal T_\theta$ is fitted in the reordered coordinates to compress the original tensor:
\begin{equation}
\label{eq:einsort_definition}
\widehat X=\Pi_\pi^{-1}\!\left[\mathcal T_\theta^{-1}(\mathcal T_\theta(\Pi_\pi X))\right].
\end{equation}
Here $\Pi_\pi$ is the permutation operator and $\theta$ specifies the
folding, tensor-network topology, and ranks. Thus, permutation itself is
lossless: it changes the arrangement presented to the factorization, not
the tensor values. Crucially, independent row/column permutations
$P_rWP_c$ preserve all singular values; useful EinSort permutations are
coupled (e.g., the column ordering may depend on the row or tensor slice).

\begin{figure}
    \centering
    \includegraphics[width=\linewidth]{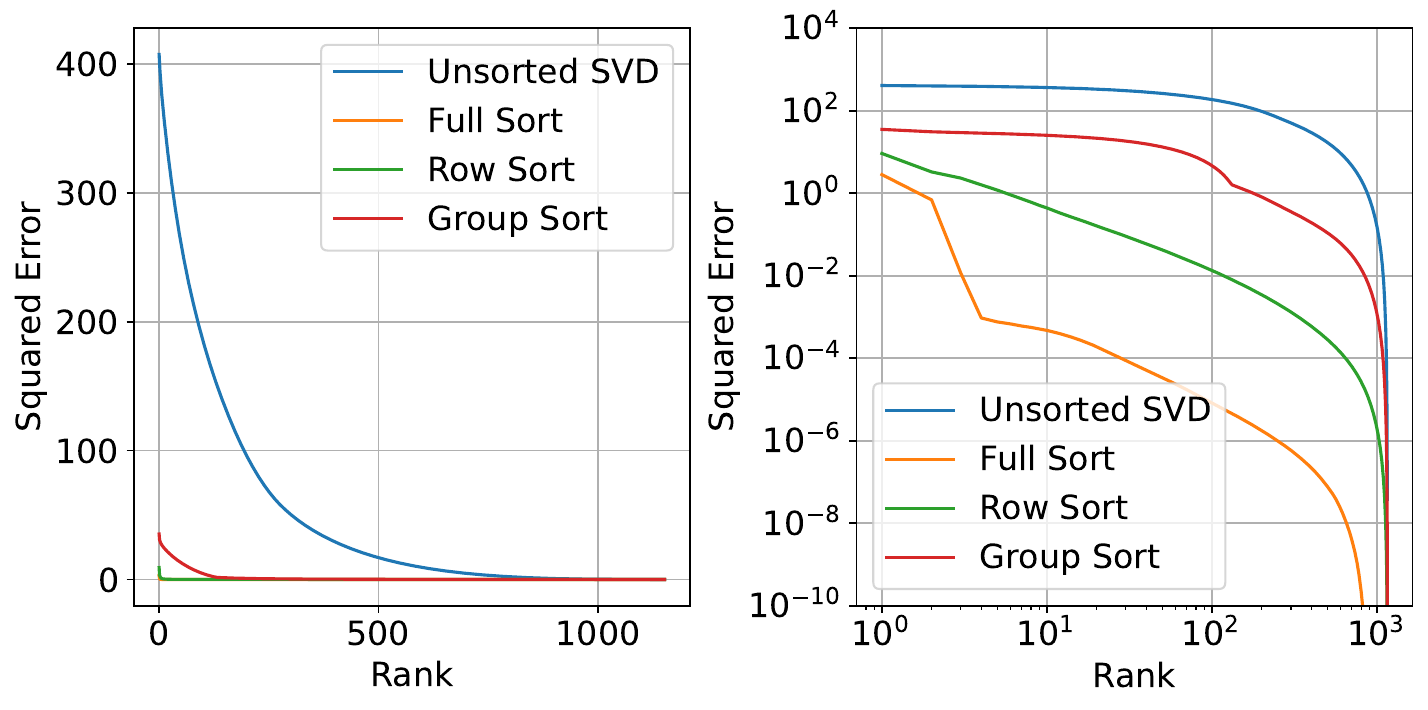}
    \caption{Sorting gain for $\pi_{0.5}$ policy decomposition.
    Plain SVD suffers a high approximation loss at low rank decomposition, while sorting can significantly reduce the error by several orders of magnitude.}
    \label{fig:eigen}
\end{figure}

For a matrix
$W\in\mathbb R^{m\times n}$ with i.i.d. entries from cumulative distribution function $F$,
let $S$ be obtained by sorting each row and let
$q_j=F^{-1}(j/(n+1))$, $j=1,\ldots,n$. 
Under some conditions, we have 
\cite[Lemma D.1]{koikeakino2026einsortsortingneedtensorizing}
\begin{equation}
\label{eq:autoeinsort_rankone}
\begin{aligned}
\frac{\|S-\mathbf 1_mq^\top\|_F}
{\|\mathbf 1_mq^\top\|_F}
&=O_{\mathbb P}(n^{-1/2}).
\end{aligned}
\end{equation}
It suggests that with index sorting, a random matrix can be asymptotically of rank-one at a larger $n$. 
For example, Fig.~\ref{fig:eigen} shows the eigen spectrum of a value-projection matrix used in the first layer of $\pi_{0.5}$ policy,
demonstrating that the sorting can drastically reduce the approximation error at low-rank regimes.

\begin{figure}[!t]
    \centering
    \includegraphics[width=\columnwidth,trim={0 0 0 0},clip]
    {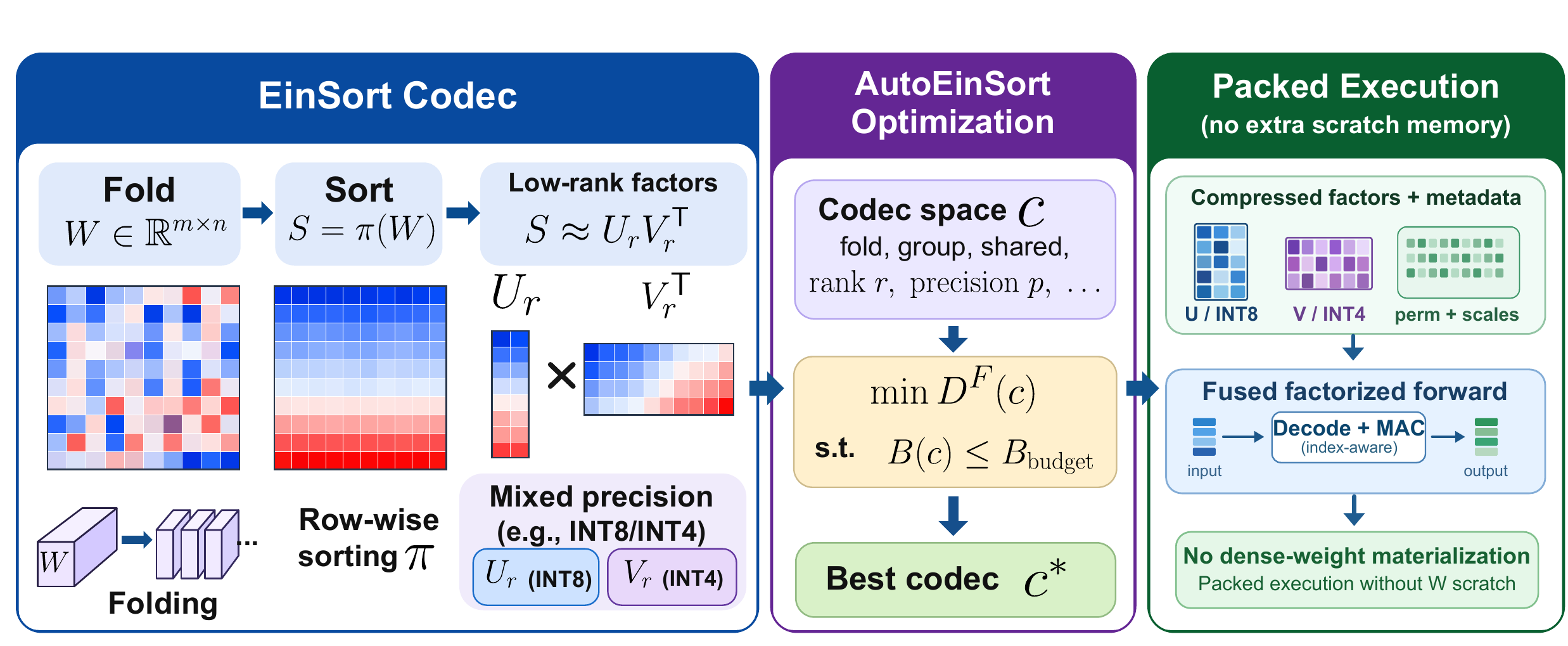}
    \caption{
    AutoEinSort framework: exposing low-rank structure through tensor folding and sorting, followed by mixed-precision factorization; selecting optimal codecs under Fisher-aware distortion and memory constraints; and enabling fused packed execution without materializing dense weight matrices.
    }
    \label{fig:autoeinsort}
\end{figure}

\begin{figure*}[!t]
    \centering
    \includegraphics[width=\textwidth]
    {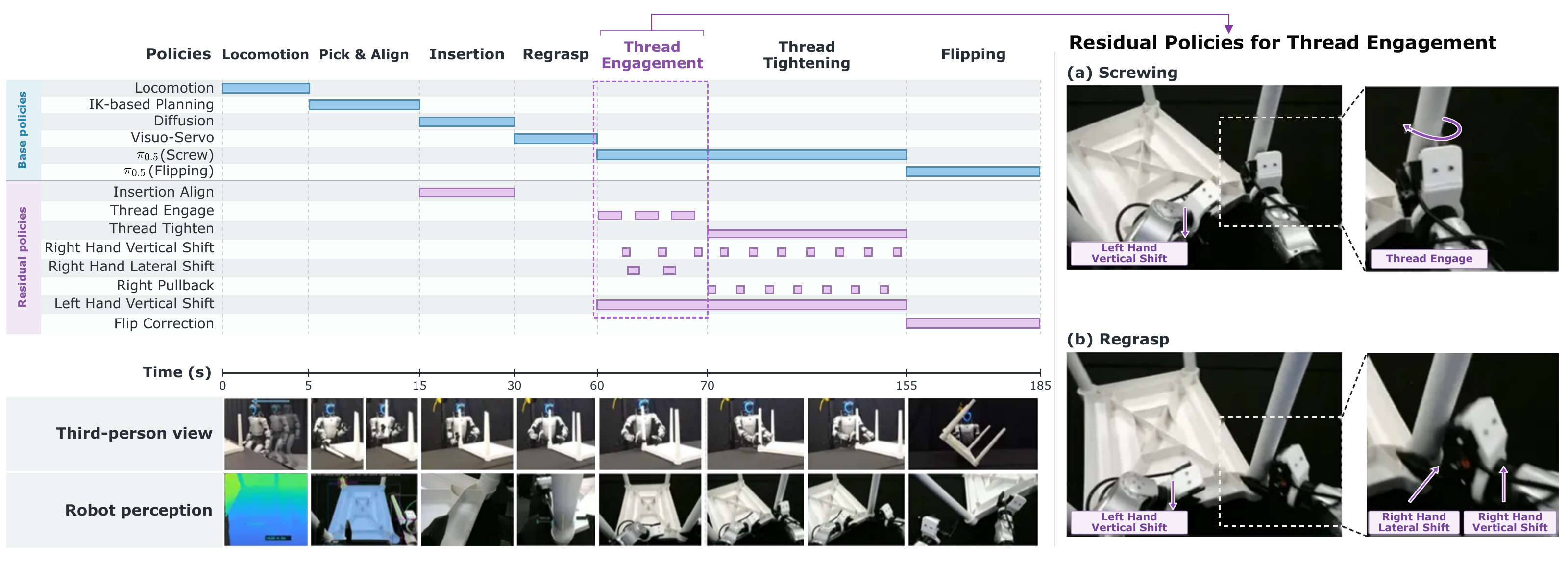}
    \caption{
    Dynamic policy activation during long-horizon humanoid
    furniture assembly.
    CHIMERA switches between heterogeneous base policies
    and selectively activates residual policies throughout
    the task.
    Third-person views and onboard visual observations
    illustrate the corresponding subtasks.
    The right panel highlights the roles of individual
    residual policies during screwing and regrasping
    in thread engagement.
    }
    \label{fig:policy_timeline}
\end{figure*}

\textbf{AutoEinSort.}
Although the original EinSort can significantly reduce tensor memory, it has technical difficulty in deployment due to a huge codec space $\theta$ for design, varying folding, tensor topology, group size, shared permutations,
gauge, sign--magnitude coding, rank, and 
factor precision.
This paper introduces a new AutoEinSort framework shown in Fig.~\ref{fig:autoeinsort}, which searches for codec candidates $c\in\mathcal C_\ell$ for each eligible
projection $W_\ell$. 
The model-wide allocator solves
\begin{equation}
\label{eq:autoeinsort_budget}
\begin{aligned}
\min_{c_\ell\in\mathcal C_\ell}\quad
&\sum_{\ell=1}^{L}D_\ell(c_\ell)\quad
\mathrm{s.t.}\;
B_{\mathrm{fixed}}+\sum_{\ell=1}^{L}B_\ell(c_\ell)
\le B_{\mathrm{target}},
\end{aligned}
\end{equation}
where $B_\ell$ counts physical factor, permutation, sign, scale, and
format-metadata bytes rather than nominal rank alone. 
This paper also extends mixed-precision tensorization from the original EinSort to improve the efficiency.

\begin{table}[t]
\centering
\caption{LIBERO success rates of AutoEinSort with
weight-only, activation-aware, and Fisher-aware 
codec allocation.
TextVQA benchmark~\cite{singh2019towards} for Qwen3-VL.
}
\label{tab:fisher}
\small
\setlength{\tabcolsep}{5pt}
\begin{tabular}{lcccc}
\toprule
Model & Compression & Weight & Activation & Fisher \\
\midrule
$\pi_{0.5}$ & 40\% & 0.00\% & 1.25\% & {\bf 81.50\%} \\
VLA-JEPA & 80\% & 97.38\% & 97.50\% & {\bf 97.75\%} \\
Qwen3-VL-8B & 40\% & 80.39\% & 80.61\% & {\bf 81.17\%} \\
\bottomrule
\end{tabular}
\end{table}

\textbf{Fisher-Aware Allocation \& Packed Execution.}
\label{sec:autoeinsort_fisher_kernels}
While the original EinSort uses weight-based compression,
AutoEinSort extends codec allocation to
Fisher-aware distortion objectives.
Secifically, we estimate an empirical
Fisher information from supervised calibration losses $\ell_s$:
\begin{equation}
\label{eq:autoeinsort_fisher}
\begin{aligned}
\widehat F_{\ell,k}
&=\frac{1}{N_{\mathrm{cal}}}\sum_s
\left(\frac{\partial\ell_s}{\partial\phi_{\ell,k}}\right)^2,\\
D_\ell^F(c)
&=\sum_k\widehat F_{\ell,k}
(\phi_{\ell,k}-\widehat\phi_{\ell,k}(c))^2.
\end{aligned}
\end{equation}
This diagonal second-order surrogate prioritizes parameters whose
perturbation is more consequential to the calibration loss. 
Modules without reliable gradients can be
protected from aggressive compression.
As shown in Table~\ref{tab:fisher},
Fisher-aware global allocation substantially improves
$\pi_{0.5}$ LIBERO success~\cite{liu2023libero} from 0.00\% to 81.50\%, while reaching
97.75\% success for VLA-JEPA~\cite{sun2026vla}.

Furthermore, we implement optimized CUDA/Triton kernels for direct
inference from compressed AutoEinSort factors, avoiding
full dense-weight materialization.
Table~\ref{tab:packed_kernel_speedup} summarizes
NVIDIA RTX 5090 benchmarks using physically packed
checkpoint weights.
Compared with standard CUDA implementations,
the optimized kernels achieve up to $4.5$-fold
acceleration for single-token inference and
approximately $2.6$ folds for 
multi-token mixed-precision projections.

\begin{table}[t]
\centering
\caption{GPU acceleration of AutoEinSort packed kernels on
NVIDIA RTX 5090. 
}
\label{tab:packed_kernel_speedup}
\small
\setlength{\tabcolsep}{6pt}
\begin{tabular}{lcc}
\toprule
\textbf{Packed codec} &
\textbf{Tokens} &
\textbf{Speedup} \\
\midrule
INT4/INT8 & 1   & \textbf{$4.47\times$} \\
INT4/INT8 & 128 & \textbf{$2.61\times$} \\
BF16     & 8   & \textbf{$2.48\times$} \\
\bottomrule
\end{tabular}
\end{table}




\section{Experimental Validation}
\label{sec:experimental_setup}

We evaluate CHIMERA on a long-horizon humanoid furniture
assembly task using a Unitree G1 robot.
As illustrated in Fig.~\ref{fig:overview}, the task involves
a sequence of heterogeneous skills, including locomotion,
object grasping, alignment, precision-critical insertion,
thread engagement, thread fastening, and table flipping. Once the robot detects the table, it uses model predictive control (MPC) to walk to it. The robot then uses the model-based approach described in Sec.~\ref{sec:overview} to grasp the leg and align it vertically. After insertion, it uses the same approach to regrasp the leg and transition to the pose required for thread engagement. We use a diffusion policy to further align and insert the leg into the hole of the table. VLA models were used for thread engagement, tightening, and table-flipping. Fig.~\ref{fig:policy_timeline} illustrates the dynamic
activation and composition of residual policies
throughout the assembly process. We observe that diffusion policy performs particularly well on insertion tasks compared to VLA, but underperforms on other tasks. One possible explanation is that noise in the training dataset is more pronounced in non-insertion tasks, where the strong generalization capabilities of large-scale pretrained models such as $\pi_{0.5}$ may provide greater robustness to imperfect demonstrations.  The long-horizon assembly evaluation covers the
entire sequence from reaching for a single table leg
to flipping the table after fastening the leg. Overall, for each task, we conduct 30 real-world trials per method and report both the success rate and the average task completion time, with the latter computed over successful trials only (Sec. \ref{sec:task_performance}).



\subsection{Task Performance}
\label{sec:task_performance}

As shown in Table~\ref{tab:task_performance},
CHIMERA consistently outperforms the $\pi_{0.5}$
baseline in terms of success rate across all
subtasks. Notably, it achieves success rates of
93.3\% and 93.3\% in alignment and insertion,
and thread engagement, respectively, whereas
the baseline fails to accomplish either task.
These results demonstrate the effectiveness
of CHIMERA in precision-critical manipulation. Furthermore, it achieves an overall success
rate of 80.0\% on the long-horizon assembly task,
with an average completion time of 230.2 seconds,
while the baseline fails to complete the task.

\subsection{Model Compression}
\label{sec:compression_evaluation}

\begin{table}[!t]
    \centering
    \caption{
    Real-world task performance over 30 trials per task. Comparison between the $\pi_{0.5}$ baseline and CHIMERA.
    }
    \label{tab:task_performance}
    \small
    \setlength{\tabcolsep}{3.5pt}
    \renewcommand{\arraystretch}{1.2}

    \resizebox{\columnwidth}{!}{
    \begin{tabular}{
        l
        r
        >{\columncolor{oursgreen}}r
        r
        >{\columncolor{oursgreen}}r
    }

    \toprule

    \multirow{2}{*}{Task}
    & \multicolumn{2}{c}{Success Rate (\%) $\uparrow$}
    & \multicolumn{2}{c}{Time (s) $\downarrow$} \\

    \cmidrule(lr){2-3}
    \cmidrule(lr){4-5}

    & $\pi_{0.5}$
    & \cellcolor{oursheader}\textbf{Ours}
    & $\pi_{0.5}$
    & \cellcolor{oursheader}\textbf{Ours} \\

    \midrule

    Grasp \& Align
    & 83.3 & \textbf{100}
    & \textbf{9.80} & 10.3 \\

    Insertion
    & 0 & \textbf{93.3}
    & -- & 15.1 \\

    Thread Engagement
    & 0 & \textbf{93.3}
    & -- & 7.23 \\

    Thread Fastening
    & 53.3 & \textbf{96.7}
    & 93.1 & \textbf{84.7} \\

    Table Flipping
    & 36.7 & \textbf{90.0}
    & 36.3 & \textbf{28.5} \\

    \midrule

    \textbf{Long-Horizon Assembly}
    & 0 & \textbf{80.0}
    & -- & 230.2 \\

    \bottomrule

    \end{tabular}
    }
\end{table}

\begin{table}[!t]
    \centering
    \caption{
    Effect of AutoEinSort on GPU memory consumption
    and task performance on an NVIDIA RTX 5090 (32 GB).
    SR denotes completion recognition accuracy for Qwen
    and screw fastening success rate for $\pi_{0.5}$.
}
    \label{tab:model_compression}
    \small
    \setlength{\tabcolsep}{4pt}
    \renewcommand{\arraystretch}{1.2}

    \resizebox{\columnwidth}{!}{
    \begin{tabular}{lrrr}

    \toprule

    Model
    & GPU Mem. (GiB) $\downarrow$
    & Reduction $\uparrow$
    & SR (\%) $\uparrow$ \\

    \midrule

    Qwen
    & 18.00 & -- & 100 \\

    \rowcolor{oursgreen}
    \quad + Compression
    & \textbf{9.00}
    & \textbf{50.0\%}
    & \textbf{100} \\

    \midrule

    $\pi_{0.5}$
    & 7.48 & -- & 96.7 \\

    \rowcolor{oursgreen}
    \quad + Compression
    & \textbf{6.77}
    & \textbf{9.5\%}
    & \textbf{96.7} \\

    \bottomrule

    \end{tabular}
    }
\end{table}

As shown in Table~\ref{tab:model_compression},
model compression reduces the GPU memory
consumption of Qwen and $\pi_{0.5}$ by 50.0\%
and 9.5\%, respectively, without degrading their observed success rates. Although Qwen and $\pi_{0.5}$ alone fit on a single GPU, the additional memory requirements of perception modules, visual affordance models, and residual policies exceed the available GPU memory without compression. Model compression enables the entire CHIMERA framework to operate on a single NVIDIA RTX 5090 GPU with 32 GB of memory.

\FloatBarrier

\section{Conclusion}
\label{sec:conclusion}

We presented CHIMERA, a compact hybrid intelligence
framework integrating heterogeneous action skills, high-level
reasoning, dynamic residual composition, and model compression.
Real-world experiments show that it achieved the challenging tasks of insertion and thread engagement trials with over 90$\%$ success rate using residual policies trained on language-guided corrections. Our model compression technique, AutoEinSort, reduced memory consumption of $\pi_{0.5}$ and halved the VLM planner’s GPU memory use from 18 to 9 GiB while maintaining their 100$\%$ success rate on the evaluated completion checks. 
Overall, we show an 80\% success rate on
long-horizon humanoid furniture assembly, compared with 0\%
for the $\pi_{0.5}$ baseline, while enabling single-GPU deployment.
Future work will explore generalization to diverse manipulation
tasks and robot embodiments.


\bibliographystyle{IEEEtran}
\bibliography{references}

\end{document}